%% file: main.tex
\newif\ifwithsupp
\withsupptrue

\PassOptionsToPackage{table}{xcolor}   
\documentclass[10pt,twocolumn,letterpaper]{article}

\usepackage[]{cvpr}      

\input{preamble}

\definecolor{cvprblue}{rgb}{0.21,0.49,0.74}
\usepackage[pagebackref,breaklinks,colorlinks,allcolors=cvprblue]{hyperref}
\hypersetup{pdftitle={Patch-Shuffle Counterfactual Distillation for Visual Reasoning}}

\def\confName{CVPR}
\def\confYear{2027}

\title{Patch-Shuffle Counterfactual Distillation for Visual Reasoning}

\author{
Yihao Quan$^{1,2}$\quad
Jiang Liu$^{1}$\quad
Ximeng Sun$^{1}$\quad
Jialian Wu$^{1}$\\
Ruixiang Tang$^{2}$\quad
Emad Barsoum$^{1}$\quad
Zicheng Liu$^{1}$\\[0.4em]
{\normalsize $^{1}$Advanced Micro Devices, Inc. (AMD)\qquad $^{2}$Rutgers University}\\[0.5em]
{\normalsize \href{https://itsqyh.github.io/pscd/}{\faGlobe~Project page}}
}

\renewenvironment{abstract}
  {\list{}{\setlength{\leftmargin}{1.5em}\setlength{\rightmargin}{\leftmargin}}%
   \item\relax\thispagestyle{empty}%
   {\centering\large\bfseries Abstract\par}\vspace{0.25\baselineskip}}
  {\endlist}
\begin{document}
\newlength{\teaserwidth}\setlength{\teaserwidth}{0.72\textwidth}
\newlength{\teasercapwidth}\setlength{\teasercapwidth}{0.77\textwidth}
\makeatletter
\patchcmd{\@maketitle}{\vskip .375in}{\vskip 0in}{}{\PackageWarning{main}{title patch failed}}
\patchcmd{\@maketitle}{\vspace*{24pt}}{\vspace*{6pt}}{}{\PackageWarning{main}{title gap patch failed}}
\patchcmd{\@maketitle}{\vspace*{12pt}}{\vspace*{4pt}}{}{\PackageWarning{main}{title end patch failed}}
\makeatother
\onecolumn
\maketitle
\vspace{-0.4em}
\input{sec/0_teaser}
\vspace{0.5em}
\input{sec/0_abstract}
\twocolumn 
\input{sec/1_intro}
\input{sec/2_method}
\input{sec/3_experiments}
\input{sec/4_related}

\input{sec/5_conclusion}
\par 
{
    \small
    \bibliographystyle{ieeenat_fullname}
    \bibliography{main}
}

\ifwithsupp
\input{sec/X_suppl}
\fi

\end{document}

%% file: preamble.tex
\usepackage{mathpazo}
\usepackage[defaultsans]{lato}

\makeatletter
\def\cvprsection{\@startsection {section}{1}{\z@}
   {-10pt plus -2pt minus -2pt}{7pt} {\large\sffamily\fontseries{eb}\selectfont}}
\def\cvprsubsection{\@startsection {subsection}{2}{\z@}
   {-8pt plus -2pt minus -2pt}{5pt} {\fontsize{11}{13.6}\sffamily\fontseries{eb}\selectfont}}
\def\cvprsubsubsection{\@startsection {subsubsection}{3}{\z@}
   {-6pt plus -2pt minus -2pt}{3pt} {\normalsize\sffamily\fontseries{eb}\selectfont}}
\makeatother
\DeclareUnicodeCharacter{22C6}{\ensuremath{\star}}

\usepackage{fontawesome5}
\usepackage{titletoc}
\usepackage{cuted}            
\usepackage{caption}          

\usepackage{mathtools}
\usepackage{bm}

\usepackage{array}
\usepackage{tabularx}
\usepackage{multirow}
\usepackage{makecell}
\usepackage{colortbl}

\usepackage{microtype}
\usepackage[indent=0pt,skip=3pt plus 1pt]{parskip}
\makeatletter
\renewcommand\paragraph{\@startsection{paragraph}{4}{\z@}%
  {5pt \@plus 1pt \@minus 1pt}{-0.8em}{\normalfont\normalsize\sffamily\fontseries{eb}\selectfont}}
\makeatother
\usepackage{xspace}

\graphicspath{{figures/}}

\newcommand{\pmci}[1]{\,{\scriptsize$\pm$#1}}

\newcommand{\method}{PSCD}

\definecolor{groupblue}{HTML}{EAF3F7}
\definecolor{grouptext}{HTML}{678895}
\definecolor{SpatialGroup}{HTML}{EAF3F7}
\definecolor{CompGroup}{HTML}{FAF2F5}
\definecolor{ourspink}{HTML}{FAF2F5}
\definecolor{ourstext}{HTML}{9A6D7D}
\definecolor{tablegroup}{RGB}{244,247,251}
\newcolumntype{C}{>{\centering\arraybackslash}X}
\newcolumntype{R}{>{\raggedleft\arraybackslash}X}
\newcommand{\bestscore}[1]{{\bfseries\boldmath #1}}
\newcommand{\secondscore}[1]{\underline{#1}}
\newcommand{\oursrow}{\rowcolor{ourspink}\textcolor{ourstext}{\textbf{\method{} (Ours)}}}
\newcommand{\grouprow}[3]{\rowcolor{#1}\multicolumn{#2}{c}{\textcolor{grouptext}{\itshape #3}}\\}

%% file: sec/0_teaser.tex
{\centering
    \captionsetup{type=figure,width=\teasercapwidth}
    \includegraphics[width=\teaserwidth]{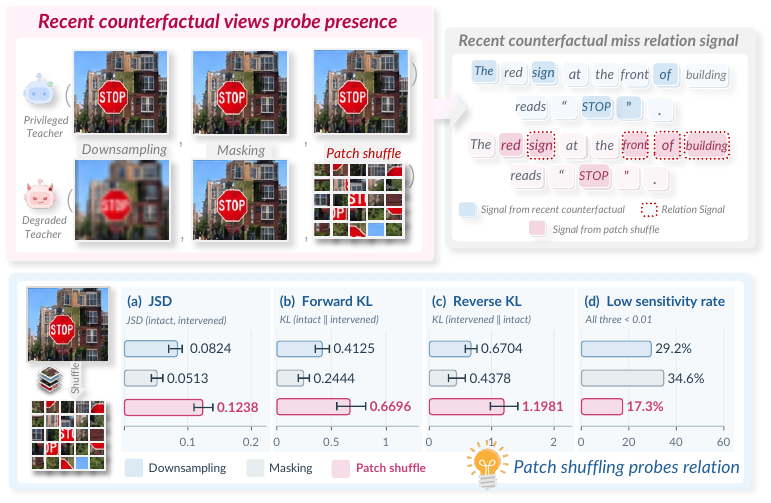}
    \caption{\textbf{Counterfactual response diagnostic.} Masking and
    downsampling often leave the counterfactual teacher signal at a relation
    word weak, while patch shuffling makes it stronger. The top left shows
    different counterfactual views. The top right shows the counterfactual
    teacher signal at each word of a fixed response, measuring how much the
    teacher's next-token prediction changes when the intact view is replaced;
    darker shading indicates a stronger signal, and the relation words are
    outlined. Subfigures (a) through (c) report the signal at the relation
    word, averaged over all probe examples and measured with three divergences
    across different counterfactual views. Subfigure (d) reports the share of
    examples whose signal at the relation word is near zero.}
    \label{fig:pscd-motivation}\par}

%% file: sec/0_abstract.tex

\begin{abstract}
Multimodal on-policy distillation (OPD) provides fine-grained, token-level
teacher guidance on student-generated reasoning responses. To target guidance
that explicitly depends on visual evidence, previous methods contrast teacher
predictions on original inputs against negative views created by masking or
downsampling. However, these negatives mainly probe evidence availability and
can miss signals for \textbf{spatial relations and visual composition}.
We introduce Patch-Shuffle Counterfactual Distillation (PSCD), which constructs
a negative visual view by shuffling patches within the teacher's evidence crop.
This \textbf{preserves local visual content within each patch while disrupting
overall spatial and structural arrangement}. At each student-generated prefix,
PSCD compares the frozen teacher's predictions on the intact and shuffled
crops. \textbf{It applies the patch-shuffle tilt only where it aligns
with the intact teacher's correction}, forming a student-anchored distillation
target. Experiments on two Qwen3.5 model scales show gains in spatial and
compositional reasoning alongside improved fine-grained visual understanding.
Among the evaluated Qwen3.5-4B-based methods, PSCD leads on almost all six spatial
benchmarks and outperforms the strongest baseline on compositional
understanding benchmarks.
\end{abstract}

%% file: sec/1_intro.tex
\section{Introduction}
\label{sec:introduction}

Multimodal on-policy distillation (OPD) trains multimodal large language
models (MLLMs) \citep{bai2025qwen3vltechnicalreport,qwenteam2026qwen35} with
fine-grained, token-level teacher guidance on the reasoning responses they
generate themselves \citep{agarwal2024onpolicydistillationlanguagemodels,
gu2024minillm}. In visual OPD, the teacher often receives a privileged
evidence crop that makes small image details easier to inspect, while the
student answers from the full image
\citep{yuan2026visionopdlearningfinedetails}. In these cases, the teacher's predictions still
mix what it sees with what the text prefix implies, which may lead to language priors. To target guidance that
explicitly depends on visual evidence, several recent methods contrast the teacher's
predictions on the original visual evidence with those on a separate negative view created by
masking or downsampling, and use the resulting difference to decide which specific tokens to
distill and how strongly \citep{zhang2026vadattributingvisualevidence,
sun2026vzeroanswerlabelfreeonpolicydistillation}.

\looseness=-1 However, these negative views mainly probe whether visual evidence is available.
Because masking hides local regions and downsampling blurs the image, the
resulting contrast only tests how predictions change when visual content
becomes harder to see. Many methods in visual contrastive decoding and
differential policies follow this same idea by degrading image visibility to
suppress language priors
\citep{leng2024visualcontrastivedecoding,lee2024delvevisualcontrastivedecoding,
gao2026thinkingdeltas}. In practice, however, simply weakening visual input is
not enough when it comes to spatial and compositional reasoning, where
accurate predictions depend on how the elements are arranged in space and how
the objects relate to one another.

\paragraph{Existing counterfactual views yield weak relational signals.}
To see whether existing counterfactuals capture such relational decisions, we
run a token-level diagnostic on a frozen teacher (\cref{fig:pscd-motivation}).
With the question and student prefix held fixed, we construct a counterfactual
view from the intact crop and measure the divergence between the teacher's
next-token predictions across the intact and counterfactual views. Both masking and downsampling produce weak responses.
Across all three divergence metrics, they yield consistently small shifts and
leave the signal near zero in about a third of the examples. As a
result, the teacher's sensitivity to spatial relations is often missed.
Details and data sources are in the Supplementary Material.

\paragraph{Patch shuffling captures sensitivity to spatial arrangement.}
\looseness=-1 To address this issue, we introduce Patch-Shuffle Counterfactual Distillation
(\method{}), which constructs a counterfactual view by permuting patches
within the teacher's evidence crop. Because the permutation keeps the pixels
inside each patch intact while altering their relative positions, contrasting
the teacher's predictions across the intact and shuffled crops mainly reflects its
sensitivity to spatial arrangement. To turn this contrast into a reliable
training signal, \method{} filters the counterfactual shifts by checking
whether they align with the intact teacher's guidance over the student's
current prediction, and then combines the aligned shifts into a token-level
distillation target. In this way, this target guides the student on both fine-grained
visual details from the intact crop and spatial and compositional relations
from the shuffled contrast.

\looseness=-1 We evaluate \method{} on Qwen3.5-4B and Qwen3.5-9B against baselines matched
in backbone, training data, and post-training budget. The spatial gains cover
relative position, perspective-taking, and depth reasoning, while
compositional gains reflect better discrimination of attribute assignments
and relations between objects. For example, the 4B model outperforms the strongest
baseline at this scale on Winoground.
The benefits also extend to tasks that require locating small regions,
recognizing fine details in high-resolution images, and interpreting complex
scenes, where the average accuracies across six fine-grained benchmarks
exceed those of most visual OPD methods. Evaluation on MMVP, MMStar, and POPE further yields the
highest three-task average at each scale, with improvements over the base
models on MMVP and POPE. Our main contributions are summarized as follows.
\begin{itemize}[leftmargin=*,itemsep=1pt,parsep=0pt,topsep=4pt]
    \item We present a token-level counterfactual diagnostic showing that
    degrading image visibility often misses the teacher's sensitivity to spatial
    relations.
    \item We introduce \method{}, an on-policy distillation method that
    contrasts intact and patch-shuffled crops to supervise both local visual
    details and spatial and compositional relations.
    \item \looseness=-1 We validate \method{} on Qwen3.5-4B and Qwen3.5-9B, achieving
    gains on the spatial, compositional, and fine-grained benchmarks while
    still preserving general visual ability.
\end{itemize}

\begin{figure*}[t]
    \centering
    \includegraphics[width=\textwidth]{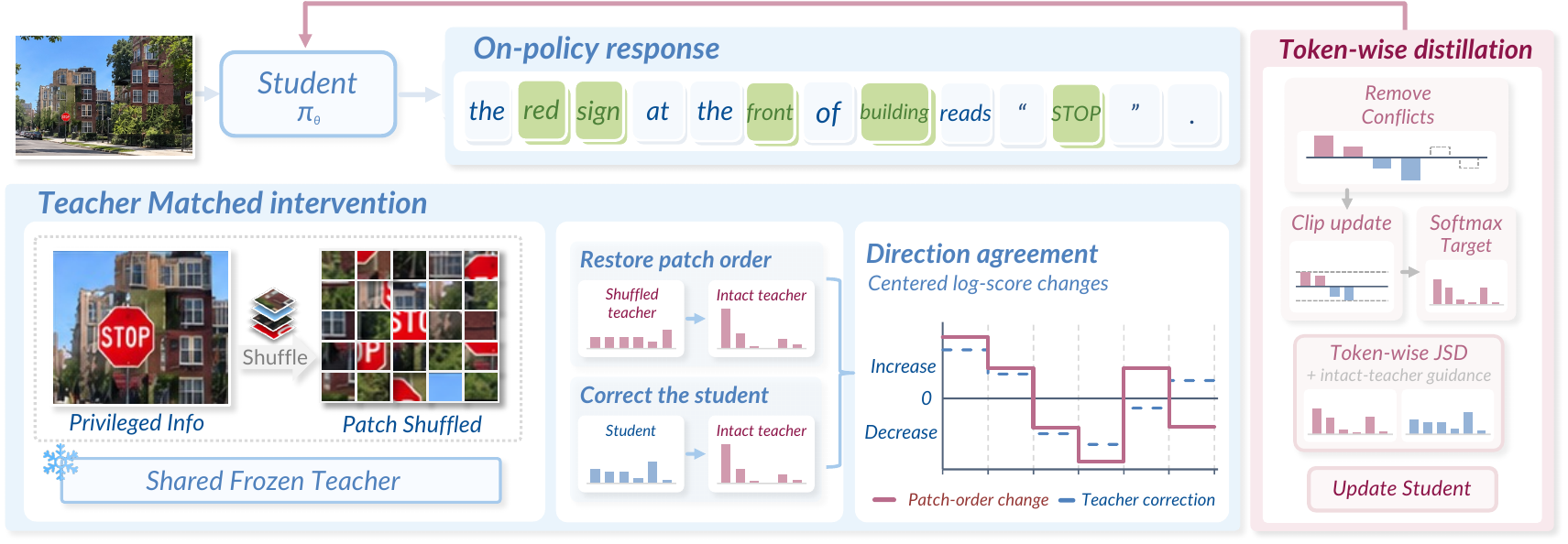}
    \caption{Overview of \method{}. The student samples an on-policy
    response from the full image. At each response prefix, a shared frozen
    teacher scores the next token on the intact evidence crop and on its
    patch-shuffled counterpart. Comparing the shuffled and intact teacher
    gives the patch-order change, and comparing the student and intact
    teacher gives the teacher correction, both defined in
    \cref{eq:correction-and-arrangement}. Tokens whose two centered
    log-score changes disagree in direction are removed; the remaining
    patch-order changes are clipped and tilt the student's distribution into
    a softmax target, as in \cref{eq:tokenwise-agreement,eq:patch-shuffle-target}.
    The student is then updated with a token-wise JSD to this target plus
    intact-teacher guidance, as in \cref{eq:full-objective}.}
    \label{fig:pscd-method}
\end{figure*}

%% file: sec/2_method.tex
\section{Learning from Patch Permutations}
\label{sec:method}

\method{} trains a student that answers from the full image with a frozen
teacher that sees a privileged evidence crop in two forms, intact and
patch-shuffled (\cref{fig:pscd-method}). The shuffled crop keeps what
the evidence contains and disrupts where it sits (\cref{sec:method-views}).
Comparing the teacher across the two crops reveals which next-token
preferences rest on the original arrangement, and comparing the intact
teacher with the student reveals which preferences the student should change.
\method{} tilts the student's own prediction toward the tokens on which both
comparisons agree (\cref{sec:method-target}) and distills this target together
with the intact teacher (\cref{sec:method-objective}).

\subsection{A Counterfactual That Changes Patch Order}
\label{sec:method-views}

Let $x$ be the full image, $q$ the question, and $c$ an evidence crop that
contains the region the question depends on. The student $p_\theta$ samples a
response $y\sim p_\theta(\cdot\mid x,q)$. We resize $c$ with the model's
vision processor and split it into $N$ non-overlapping blocks
$c_1,\dots,c_N$ on a regular grid. A random permutation $\pi$ of the grid
positions, fixed for each training example, gives the shuffled crop
\begin{equation}
    c^\pi_i=c_{\pi(i)},\qquad i=1,\dots,N.
    \label{eq:patch-shuffle}
\end{equation}
The two crops therefore hold the same multiset of blocks and differ only in
where each block is placed. Color, texture, and object parts inside a block
are untouched, while adjacency, relative position, and the pairing between
objects and their attributes are broken. For a red square to the left of a
blue circle, the shuffled crop still shows red and blue pieces but no longer
shows which shape is on the left. For Qwen3.5 we use a $16\times16$ grid, so
each block of a $512\times512$ processed crop covers $32\times32$ pixels.

\begin{figure*}[t]
    \centering
    \includegraphics[width=0.78\textwidth]{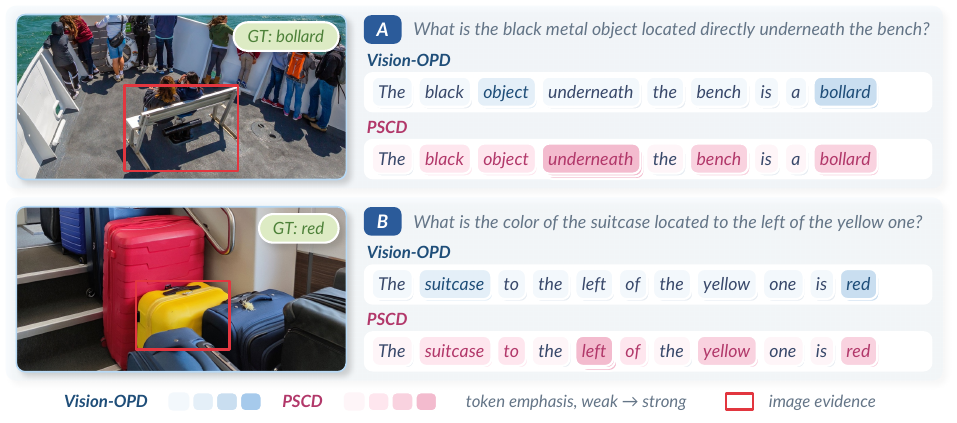}
    \caption{Schematic comparison of token-level distillation emphasis for
    Vision-OPD and \method{} on two spatial questions from the training set:
    the object directly underneath the bench (A) and the suitcase to the left
    of the yellow one (B). Each chip marks one response position; darker
    shading and stacked cards qualitatively indicate a stronger training
    signal, which for \method{} comes from the token-level JSD term in
    \cref{eq:full-objective}. Red boxes mark the image evidence for each answer.}
    \label{fig:mainfig}
\end{figure*}

\subsection{Turning Patch Order into Supervision}
\label{sec:method-target}

At each prefix $y_{<t}$ of the student's response, three next-token
distributions share the same text context: the student's
$p^{S}_t=p_\theta(\cdot\mid x,q,y_{<t})$ and the frozen teacher's $p^{c}_t$
and $p^{\pi}_t$ on the intact and shuffled crops. We compare them on a shared
support $\mathcal V_t$, the student's top-$K$ tokens plus one bucket for the
remaining mass, and write $\bar z=z-\operatorname{mean}_{v\in\mathcal V_t}z(v)$
for a vector centered on this support. Two centered log ratios describe every
candidate token $v$:
\begin{equation}
    o_t=\overline{\log\frac{p^{c}_t}{p^{\pi}_t}},\qquad
    r_t=\overline{\log\frac{p^{c}_t}{p^{S}_t}}.
    \label{eq:correction-and-arrangement}
\end{equation}
\looseness=-1 The patch-order change $o_t(v)$ is positive when restoring the original order
makes the teacher prefer $v$ more. The teacher correction $r_t(v)$ is positive
when the intact teacher prefers $v$ more than the student does. Neither is
enough alone: a large $o_t(v)$ shows that $v$ depends on the arrangement, not
that the student is wrong about it, and a large $r_t(v)$ shows a correction,
not that the arrangement causes it. \method{} therefore keeps the patch-order
change only on the agreement set
\begin{equation}
    \mathcal A_t=\{\,v\in\mathcal V_t:\ o_t(v)\,r_t(v)>0\,\},
    \label{eq:tokenwise-agreement}
\end{equation}
where the arrangement and the correction point in the same way. For a question
about which side an object is on, \emph{left} enters $\mathcal A_t$ when the
intact order raises it and the student underrates it, and \emph{right} enters
with a negative value when the intact order lowers it and the student
overrates it. All tokens with conflicting signs are removed from the tilt.

The target then starts from the student's own prediction and tilts it only on
the agreement set:
\begin{equation}
    q_t(v)\;\propto\;
    \begin{cases}
      p^{S}_t(v)\,\exp\!\big(\operatorname{clip}_{\kappa}\,o_t(v)\big),
        & v\in\mathcal A_t,\\[2pt]
      p^{S}_t(v), & \text{otherwise},
    \end{cases}
    \label{eq:patch-shuffle-target}
\end{equation}
\looseness=-1 where $\operatorname{clip}_{\kappa}$ limits each value to $[-\kappa,\kappa]$.
We call $q_t$ the order-tilted target. Tokens outside $\mathcal A_t$ keep
their relative odds under the student, and the bound $\kappa$ keeps a single
token from dominating the update when the patch-order change is large.

\subsection{Learning Objective}
\label{sec:method-objective}

Because the tilt follows the patch-order change, $q_t$ carries only the part
of the correction that the arrangement explains. We therefore also distill
the intact teacher, which supplies the fine visual details that the crop
makes visible. With $\operatorname{sg}$ denoting
stop-gradient, the training objective that we minimize over all valid response
positions $\mathcal T$ is
\begin{equation}
    \mathcal L=\frac{1}{|\mathcal T|}\sum_{t\in\mathcal T}
    \Big[D_{\mathrm{JS}}\big(\operatorname{sg}(q_t),p^{S}_t\big)
    +\eta\,D_{\mathrm{JS}}\big(\operatorname{sg}(p^{c}_t),p^{S}_t\big)\Big].
    \label{eq:full-objective}
\end{equation}
The student learns on its own generated prefixes and answers from the full
image at test time; both crops serve only to build its targets.
\Cref{fig:mainfig} schematically compares where Vision-OPD and
\method{} place stronger token-level distillation emphasis in two responses.

%% file: sec/3_experiments.tex
\section{Experiments}

\input{table/spatial_compositional_results}

\subsection{Experimental Setup}
\label{sec:experimental-setup}

\paragraph{Implementation details.}
\looseness=-1 We follow the experimental setup from Vision-OPD \citep{yuan2026visionopdlearningfinedetails} to train both the Qwen3.5-4B and Qwen3.5-9B models on $6{,}241$ synthetic visual question-answering examples, ensuring zero overlap with all evaluation benchmarks. For each training prompt, we sample eight on-policy responses from the current student policy.

\looseness=-1 We use \clubpenalty=10000 a frozen copy of the initial student model as the teacher. \method{}
optimizes token-level Jensen--Shannon divergence between the student and the
order-tilted target in \cref{eq:patch-shuffle-target} over the student's top-100 vocabulary
choices, with remaining probabilities grouped into a tail bucket, and adds
the intact-teacher guidance term in \cref{eq:full-objective}.
Our training is conducted on $8\times\text{AMD Instinct MI355X}$ GPUs with the following hyperparameters:
batch size of $96$, $8$ rollouts per prompt, learning rates of $2\times10^{-6}$ and $5\times10^{-7}$ for the 4B and 9B models, respectively, tilt bound $\kappa=2.0$, and guidance weight $\eta=0.1$.

\paragraph{Baselines.}
\looseness=-1 We compare \method{} with three categories of baselines in
\cref{tab:benchmark-series,tab:main-results}. \textbf{(1) Proprietary MLLMs},
including GPT-5.2 and GPT-5.4 \citep{openai2025gpt52,openai2026gpt54}, and
Gemini 3 Flash and Gemini 3.1 Pro
\citep{googledeepmind2025gemini3flash,googledeepmind2026gemini31pro}. \textbf{(2) Large open-source
MLLMs}, including Kimi-K2.6 \citep{moonshotai2026kimik26}
and GLM-4.6V \citep{zhipuai2026glm46v}. \textbf{(3) Recent visual OPD methods
trained on the same Qwen3.5 backbones} (along with the pretrained Qwen3.5-4B
and Qwen3.5-9B models \citep{qwenteam2026qwen35}), including Vision-OPD
\citep{yuan2026visionopdlearningfinedetails}, V-Zero
\citep{sun2026vzeroanswerlabelfreeonpolicydistillation}, and VAD
\citep{zhang2026vadattributingvisualevidence}.

\input{table/main_results}

\paragraph{Benchmarks.}
We evaluate four categories of visual benchmarks. \textbf{(1) Spatial
reasoning}, using SAT \citep{ray2025sat}, OmniSpatial \citep{jia2025omnispatial},
VSR \citep{liu2023visualspatialreasoning}, DA-2K \citep{yang2024depthanythingv2},
and CV-Bench 2D/3D \citep{tong2024cambrian1fullyopenvisioncentric} to test
relative positions, perspective-taking, and relative depth. \textbf{(2)
Compositional understanding}, using Winoground \citep{thrush2022winoground},
SugarCrepe++ \citep{dumpala2024sugarcrepeplusplus}, and CRPE
\citep{wang2024allseeingv2} to assess multi-object interactions and
structural relations. \textbf{(3) Fine-grained visual understanding}, using
V$^\star$ \citep{wu2023vguidedvisualsearch}, ZoomBench
\citep{wei2026zoomingzoomingregiontoimagedistillation}, HRBench at 4K and 8K
\citep{wang2024divideconquercombinetrainingfree}, and MME-RealWorld in English
and Chinese \citep{zhang2025mmerealworldmultimodalllmchallenge} to evaluate
evidence localization, high-resolution detail recognition, and perception in
complex scenes. \textbf{(4) Broader visual capability}, using MMVP
\citep{tong2024eyeswideshutexploring}, MMStar
\citep{chen2024rightwayevaluatinglarge}, and POPE
\citep{li-etal-2023-evaluating} to measure visual perception, general
multimodal reasoning, and object hallucination. The six fine-grained results
in \cref{tab:main-results} follow the official Vision-OPD evaluation
pipeline with GPT-OSS-120B \citep{openai2025gptossmodelcard} as the judge.
More evaluation details are in the Supplementary Material.

\subsection{Main Results}
\label{sec:main-results}

\paragraph{Learning from Patch Shuffling Improves Spatial and Compositional Reasoning.}
Spatial relations and attribute bindings depend on how visual elements fit
together, not just whether each element is visible. Patch shuffling provides
a direct training signal for this organization. It keeps the pixels inside
each patch unchanged, preserving local color, texture, and shape, while moving
the patches away from their original positions and breaking the relations
between them. Comparing the teacher's predictions on the intact and shuffled
views reveals which corrections depend on the original arrangement.

\Cref{tab:benchmark-series} shows that \method{} has the highest spatial
and compositional averages among the scale-matched methods at both model scales. At
4B, it leads on every individual spatial and compositional benchmark except
DA-2K and SugarCrepe++, and its two averages exceed those of the strongest
baseline. At 9B, it leads on every benchmark, and both of its averages exceed
those of the best competing baseline at that scale.

The gains hold across almost all relative position, perspective, depth, and binding
tasks. Patch shuffling keeps the local features needed to recognize each
object while disrupting their layout, so the distillation signal separates
answers that rest on local evidence from answers that depend on a coherent
layout or on the right attribute assignment. Keeping local content while
perturbing structure therefore gives an effective training signal for spatial
and compositional reasoning.

\paragraph{Privileged Evidence Crops Extend the Benefits to Fine-Grained Visual Understanding.}
The intact evidence crop complements the relational signal from patch
shuffling by making fine visual details easier for the teacher to resolve.
Fine-grained visual reasoning often depends on evidence that occupies only a
small part of the full image. During training, the teacher sees a crop that
places this region in a clear view, while the student must answer from the
original image. The crop reduces distraction from the surrounding scene.
Learning from the teacher's corrections helps the student find and use the
same evidence in the full image.

\looseness=-1 \Cref{tab:main-results} shows gains over the pretrained models at both
scales. \method{} improves on Qwen3.5 in all six benchmarks at both scales,
raising the six-task average at both scales. Among the matched
Qwen3.5 methods, it has the highest six-task average at both scales, and it
leads on V$^\star$ and HRBench at both scales.
These results show that \method{} improves fine-grained visual understanding
alongside its spatial and compositional gains.

\paragraph{Generalization to Broader Visual Tasks.}
\looseness=-1 We next ask whether the gains in spatial, compositional, and fine-grained
reasoning come at the expense of broader visual ability. We evaluate
\method{} on MMVP \citep{tong2024eyeswideshutexploring}, MMStar
\citep{chen2024rightwayevaluatinglarge}, and POPE
\citep{li-etal-2023-evaluating} to examine visual perception, general multimodal reasoning, and object hallucination, respectively.

\input{table/held_out_generalization}

\method{} achieves the highest three-task average at both scales
(\cref{tab:holdout-results}), improving over the base model at both
scales. The gains in spatial, compositional, and
fine-grained reasoning therefore do not come at the cost of broader visual
ability.

\subsection{Ablation Study and Analysis}

\begin{figure}[t]
  \centering
  \includegraphics[width=\columnwidth,trim=0 0 0 2,clip]{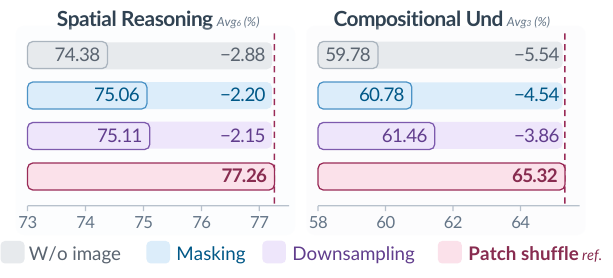}
  \caption{Counterfactual-view ablation on Qwen3.5-4B. Only the negative view changes. Scores (\%) follow \cref{tab:benchmark-series}. Dashed lines mark patch shuffle; labels give differences in points. Patch shuffle achieves the best spatial and compositional averages among all negative views, with the larger margin on compositional understanding.}
  \label{fig:counterfactual-view-ablation}
\end{figure}

\paragraph{Counterfactual View Ablation.}
To isolate the effect of the counterfactual signal, we train the same PSCD
recipe with four negative teacher views: no image, or a downsampled, masked, or patch-shuffled
evidence crop. All variants retain the intact teacher crop as the positive
view and use the full-image student at inference.
\Cref{fig:counterfactual-view-ablation} compares their downstream
spatial and compositional benchmark averages. With the PSCD training recipe
held fixed, patch shuffle achieves the best results among the four
negative views. It scores 77.26 on spatial reasoning and 65.32 on compositional understanding, exceeding the strongest alternative by 2.15 and 3.86 points, respectively. The larger compositional gain suggests that disrupting patch arrangement provides useful supervision for visual relations and bindings. These results support patch shuffling as an effective counterfactual signal for PSCD.

\begin{figure}[!h]
  \centering
  \includegraphics[width=0.92\columnwidth]{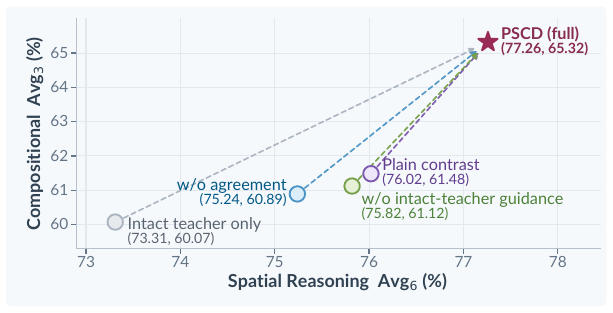}
  \caption{Component ablation on Qwen3.5-4B. Each point gives the spatial ($\operatorname{Avg}_6$) and compositional ($\operatorname{Avg}_3$) averages (\%) from \cref{tab:benchmark-series}; arrows point from each ablated variant to the full \method{}.}
  \label{fig:component-ablation}
\end{figure}

\begin{figure}[t]
  \centering
  \includegraphics[width=0.90\columnwidth]{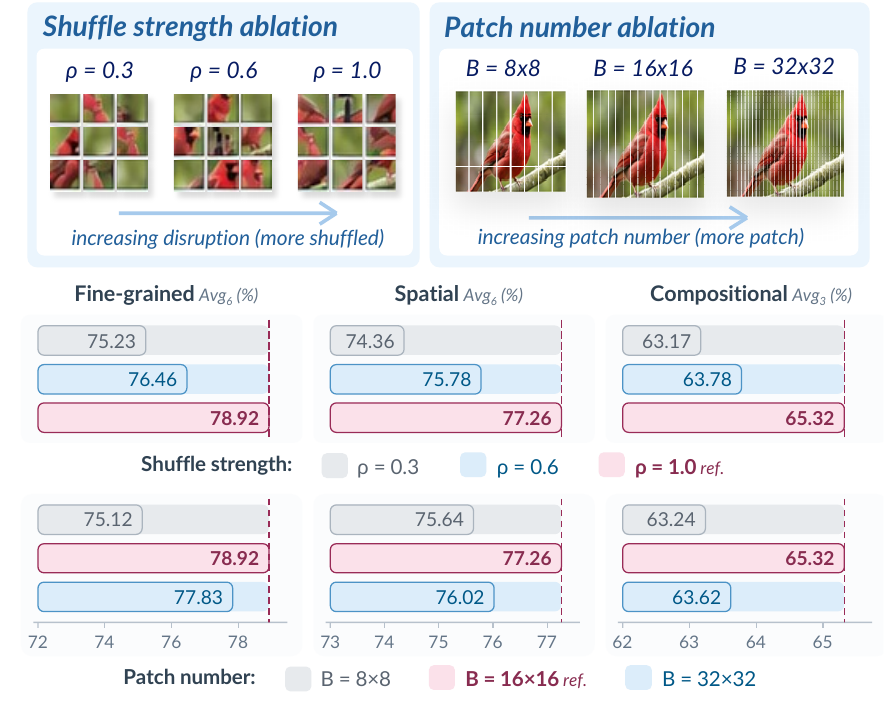}
  \caption{Shuffle strength and patch number on Qwen3.5-4B. Top: increasing
  $\rho$ selects more patches for permutation on a fixed grid, and
  increasing $B$ divides the same crop into more patches; the original crop
  shows the patch grid partitions before any permutation is applied. Bottom:
  fine-grained, spatial, and compositional averages (\%) from
  \cref{tab:main-results,tab:benchmark-series} for $\rho\in\{0.3,0.6,1.0\}$ at
  $B=16\times16$ and for $B\in\{8\times8,16\times16,32\times32\}$ at
  $\rho=1.0$. Dashed lines mark the shared $(\rho,B)=(1.0,16\times16)$
  reference.}
  \label{fig:patch-ablation}
\end{figure}

\begin{figure*}[t]
    \centering
    \includegraphics[width=0.95\textwidth]{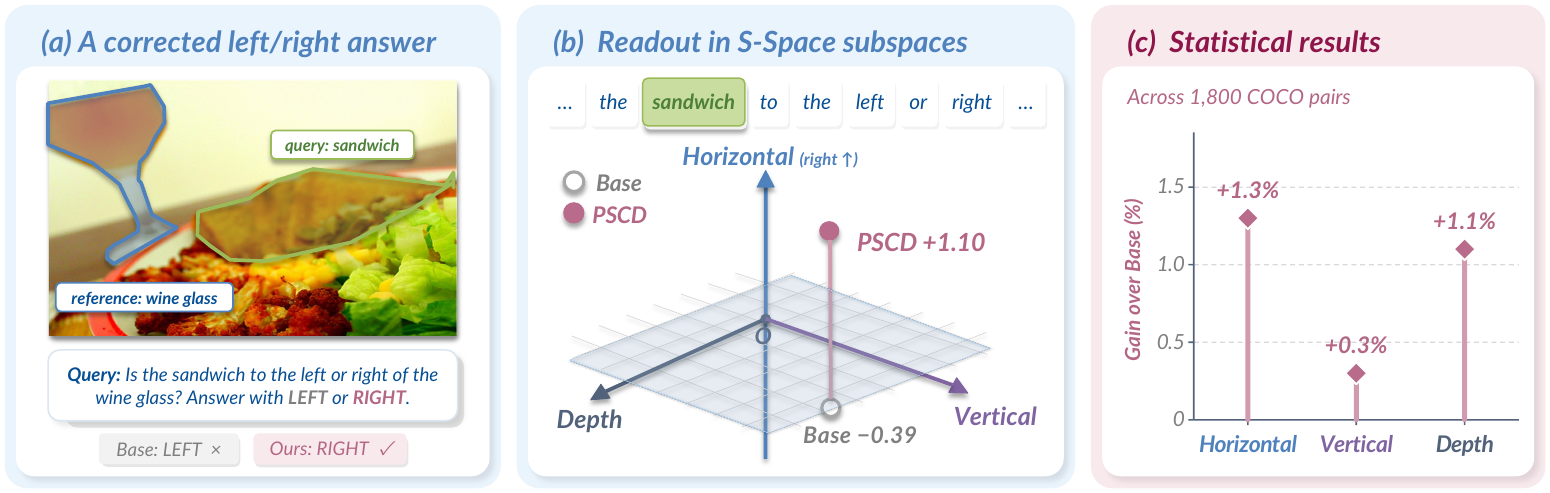}
    \caption{\textbf{Spatial understanding analyzed with S-Space on $1{,}800$ COCO object pairs.}
    (a) \method{} corrects the base model's left/right judgment for a sandwich relative to a wine glass.
    (b) The corresponding S-Space horizontal readout shifts from $-0.39$ (left) to $+1.10$ (right).
    (c) Gains over the base model are positive for horizontal, vertical, and depth.
    S-Space details are in the Supplementary Material.}
    \label{fig:sspace-analysis}
\end{figure*}

\paragraph{Component Ablation.}
We ablate the target construction on Qwen3.5-4B (\cref{fig:component-ablation}).
Removing the candidate-wise agreement check, so that the patch-order change
tilts every candidate in $\mathcal V_t$, lowers both averages. Dropping the
intact-teacher guidance from the objective also lowers both averages. Distilling only
the intact teacher, without the order-tilted target, gives the lowest spatial
and compositional scores. A plain contrast that adds the patch-order change to
the intact teacher's log-probabilities comes closest to \method{} on spatial
reasoning but remains clearly below it on compositional understanding. Each
component therefore contributes to the gains of \method{}.

\paragraph{Shuffle Strength and Patch Number.}
\looseness=-1 We vary the fraction $\rho$ of patches selected for permutation and the patch
grid $B$ on the same evidence crops. At $B=16\times16$, we test
$\rho\in\{0.3,0.6,1.0\}$ by permuting patches among $\lceil\rho N\rceil$ of
the $N$ grid positions, leaving the rest unchanged. At $\rho=1.0$, we vary
$B\in\{8\times8,16\times16,32\times32\}$; each crop is resized to dimensions
divisible by 32, so denser grids contain more, smaller patches. All five
configurations use the same Qwen3.5-4B initialization, frozen teacher,
training examples, target construction, budget, and evaluation protocol. The
two sweeps share $(\rho,B)=(1.0,16\times16)$ as their reference.
\Cref{fig:patch-ablation} illustrates the controls (top) and reports the
results (bottom).

At a fixed grid, increasing shuffle coverage improves all three task groups,
consistent with broader disruption exposing more useful cross-patch
dependencies. Grid resolution has a different effect: all three task groups
peak at the intermediate $16\times16$ partition and then recede at $32\times32$.
This pattern suggests that very fine shuffling can fragment texture continuity
and scene layout enough to weaken the relation and binding contrasts that the
student learns from.

\subsection{Probing Spatial Features via S-Space}
\label{sec:sspace-analysis}

\looseness=-1 To verify that the benefits of \method{} extend to the spatial information
encoded in the model, we apply S-Space~\citep{shi2026sspace} to probe the
hidden states of the base and \method{}-trained Qwen3.5-4B models on
$1{,}800$ COCO object pairs. S-Space linearly reads out object coordinates
along the horizontal, vertical, and depth axes directly from intermediate
representations. In the example of \cref{fig:sspace-analysis}(a,b), \method{}
corrects a left/right judgment, and the horizontal readout of the query object
moves from the left side to the right side. Across all pairs, the gains over
the base model are positive on all three axes, with the largest gains on the
horizontal and depth axes (\cref{fig:sspace-analysis}(c)).

\subsection{Attention to Object Pairs in Spatial Questions}
\label{sec:attention-analysis}

\begin{figure}[t]
    \centering
    \includegraphics[width=0.85\linewidth,trim=0 153 227.6 0,clip]{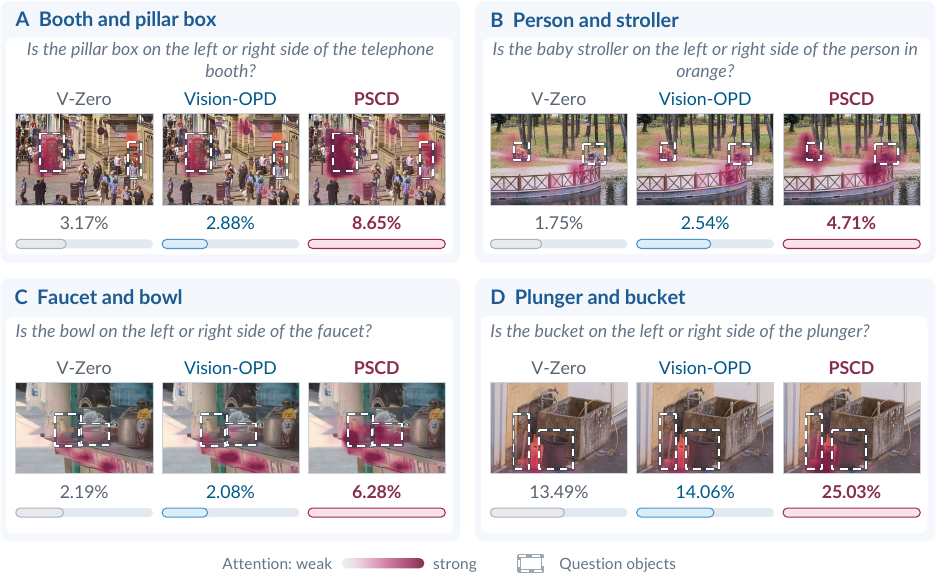}\\[2pt]
    \includegraphics[width=0.85\linewidth,trim=104.5 3 122.3 263.5,clip]{figures/attention_relation_grid.pdf}
    \caption{After \method{} training, attention covers both objects in a
    spatial question. Attention maps of V-Zero, Vision-OPD, and \method{}
    (4B) on a V$^\star$ relation question. Dashed boxes mark the two question objects, and percentages give the share of attention inside them. All models see the full image.}
    \label{fig:patch-shuffle-attention}
\end{figure}

\looseness=-1 To see how training changes where the student looks, we visualize the
attention of the 4B student models on a V$^\star$ \citep{wu2023vguidedvisualsearch}
question that asks for the left--right relation between two objects. We take
the attention from the final answer token to all visual tokens in four
full-attention layers of Qwen3.5-4B, average it uniformly over heads and layers, and
display it as a heatmap overlaid on the image.

\Cref{fig:patch-shuffle-attention} shows a clear qualitative pattern. The
two baselines tend to concentrate on one of the two objects, while the student
trained with \method{} attends to both objects and places more attention on the
object pair. Training with patch-shuffled contrasts therefore leads to
attention patterns that cover the object pairs that such complex spatial questions ask about.

%% file: table/spatial_compositional_results.tex
\begin{table*}[t]
\centering
\caption{Spatial reasoning and compositional understanding accuracies (\%, higher is better). CV is the unweighted mean of CV-Bench 2D and 3D; $\operatorname{Avg}_6$ weights the six spatial tasks equally. $\operatorname{Avg}_3$ averages the three compositional tasks. For each Qwen3.5 scale, best is \textbf{bold} and second-best \underline{underlined}. Omni = OmniSpatial; Wino = Winoground; Sugar++ = SugarCrepe++. Results of the Qwen3.5-based models are averaged over three seeds.}
\label{tab:benchmark-series}
\small
\setlength{\tabcolsep}{3pt}
\renewcommand{\arraystretch}{0.98}
\begin{tabularx}{\textwidth}{@{}l c *{6}{C} @{\hspace{8pt}} *{4}{C}@{}}
\toprule
& & \multicolumn{6}{c}{\cellcolor{SpatialGroup}\textbf{Spatial Reasoning}}
& \multicolumn{4}{c}{\cellcolor{CompGroup}\textbf{Compositional Understanding}} \\
\cmidrule(lr){3-8}\cmidrule(l){9-12}
Model & Param. & SAT & Omni & VSR & DA-2K & CV & $\operatorname{Avg}_6$ & Wino & Sugar++ & CRPE & $\operatorname{Avg}_3$ \\
\midrule
\grouprow{groupblue}{12}{Closed-Source Models}
Gemini 3 Flash & -- & 72.50 & 59.17 & 86.50 & 82.78 & 89.33 & 79.93 & 86.88 & 74.03 & 78.10 & 79.67 \\
Gemini 3.1 Pro & -- & 82.50 & 64.47 & 86.87 & 84.71 & 89.74 & 83.00 & 88.44 & 74.03 & 78.29 & 80.25 \\
GPT-5.2 & -- & 70.33 & 51.79 & 75.99 & 61.51 & 81.32 & 70.38 & 53.00 & 50.58 & 67.75 & 57.11 \\
GPT-5.4 & -- & 59.67 & 58.12 & 78.50 & 59.04 & 80.38 & 69.35 & 54.75 & 58.97 & 67.26 & 60.33 \\
\midrule
\grouprow{groupblue}{12}{Large Open-Source Models}
GLM-4.6V & 106B & 64.33 & 43.97 & 76.45 & 62.04 & 75.22 & 66.20 & 50.75 & 56.97 & 67.02 & 58.25 \\
Kimi-K2.6 & 1T & 76.00 & 54.27 & 81.55 & 56.04 & 81.26 & 71.73 & 47.25 & 61.09 & 65.90 & 58.08 \\
\midrule
\grouprow{tablegroup}{12}{Qwen3.5-4B Scale}
Qwen3.5-4B & 4B & 60.33 & 50.71 & 77.25 & \secondscore{75.37} & 83.18 & 71.67 & \secondscore{56.17} & 55.74 & 66.27 & \secondscore{59.39} \\
Vision-OPD & 4B & 70.67 & 48.31 & 79.54 & 68.05 & 85.63 & 72.97 & 42.00 & 61.11 & 68.03 & 57.05 \\
V-Zero & 4B & 73.00 & 50.03 & \secondscore{83.55} & \bestscore{75.85} & 87.01 & \secondscore{76.08} & 32.33 & \bestscore{65.27} & 63.02 & 53.54 \\
VAD & 4B & \secondscore{73.67} & \secondscore{50.75} & 81.81 & 74.27 & \secondscore{87.62} & 75.96 & 45.83 & 61.28 & \secondscore{70.25} & 59.12 \\
\oursrow & 4B & \bestscore{76.00} & \bestscore{52.73} & \bestscore{83.96} & 74.55 & \bestscore{88.17} & \bestscore{77.26} & \bestscore{60.00} & \secondscore{64.44} & \bestscore{71.52} & \bestscore{65.32} \\
\midrule
\grouprow{tablegroup}{12}{Qwen3.5-9B Scale}
Qwen3.5-9B & 9B & \secondscore{73.00} & 45.92 & 81.07 & 74.23 & 85.65 & 74.25 & \secondscore{52.08} & 53.32 & \secondscore{72.02} & 59.14 \\
Vision-OPD & 9B & 69.67 & 47.10 & 82.32 & 78.40 & 86.15 & 74.97 & 46.92 & 59.84 & 71.08 & 59.28 \\
V-Zero & 9B & 67.67 & 50.08 & \secondscore{83.67} & 77.01 & 85.80 & 75.00 & 45.83 & 62.14 & 67.99 & 58.65 \\
VAD & 9B & 71.33 & \secondscore{52.12} & 83.33 & \secondscore{78.69} & \secondscore{87.48} & \secondscore{76.74} & 51.92 & \secondscore{64.15} & 71.23 & \secondscore{62.43} \\
\oursrow & 9B & \bestscore{74.33} & \bestscore{53.88} & \bestscore{84.48} & \bestscore{79.21} & \bestscore{88.10} & \bestscore{78.02} & \bestscore{53.17} & \bestscore{66.01} & \bestscore{73.00} & \bestscore{64.06} \\
\bottomrule
\end{tabularx}
\end{table*}

%% file: table/main_results.tex
\begin{table*}[t]
  \centering
  \caption{Fine-grained visual performance on six benchmarks. Rows above the Qwen3.5 block show external reference models. All entries use the same official evaluation pipeline. Values are accuracies (\%), and $\operatorname{Avg}_6$ is the unweighted mean. For each Qwen3.5 scale, best is \textbf{bold} and second-best \underline{underlined}. Results of the Qwen3.5-based models are averaged over three seeds.}
  \label{tab:main-results}
  \small
  \setlength{\tabcolsep}{3pt}
  \renewcommand{\arraystretch}{0.98}
  \begin{tabularx}{\textwidth}{@{}l c *{7}{C}@{}}
    \toprule
    Model & Param.
    & V$^\star$ & Zoom
    & \makecell{HR-Bench\\[-2pt]4K} & \makecell{HR-Bench\\[-2pt]8K}
    & \makecell{MME-RW\\[-2pt]EN} & \makecell{MME-RW\\[-2pt]CN}
    & $\operatorname{Avg}_6$ \\
    \midrule


    \grouprow{groupblue}{9}{Closed-Source Models}
    Gemini 3 Flash & -- & 85.39 & 61.49 & 87.25 & 85.00 & 73.15 & 71.66 & 77.32 \\
    Gemini 3.1 Pro & -- & 88.48 & 62.01 & 88.12 & 84.50 & 73.32 & 71.81 & 78.04 \\
    GPT-5.2        & -- & 84.59 & 54.71 & 84.64 & 78.48 & 71.82 & 67.43 & 73.61 \\
    GPT-5.4        & -- & 85.83 & 57.94 & 86.15 & 78.10 & 74.16 & 70.50 & 75.45 \\
    \midrule

    \grouprow{groupblue}{9}{Large Open-Source Models}
    GLM-4.6V  & 106B & 83.20 & 52.59 & 83.87 & 80.13 & 66.23 & 66.30 & 72.05 \\
    Kimi-K2.6 & 1T   & 83.77 & 54.67 & 83.62 & 79.25 & 69.88 & 66.81 & 73.00 \\
    \midrule

    \grouprow{tablegroup}{9}{Qwen3.5-4B Scale}
    Qwen3.5-4B & 4B & 82.20 & 48.28 & 85.75 & 81.38 & 63.89 & 63.58 & 70.85 \\
    V-Zero     & 4B & 88.48 & 56.45 & 84.88 & 78.75 & 73.49 & 70.45 & 75.42 \\
    Vision-OPD & 4B & 89.53 & 59.41 & 81.75 & 80.12 & 74.51 & 70.17 & 75.92 \\
    VAD        & 4B & \secondscore{93.19} & \secondscore{60.55} & \secondscore{86.12} & \secondscore{83.04} & \bestscore{76.31} & \secondscore{72.42} & \secondscore{78.61} \\
    \oursrow   & 4B & \bestscore{94.07} & \bestscore{60.91} & \bestscore{86.50} & \bestscore{83.25} & \secondscore{76.07} & \bestscore{72.69} & \bestscore{78.92} \\
    \midrule

    \grouprow{tablegroup}{9}{Qwen3.5-9B Scale}
    Qwen3.5-9B & 9B & 84.82 & 51.76 & 84.38 & 81.46 & 71.02 & 65.23 & 73.11 \\
    V-Zero     & 9B & 87.43 & 53.10 & 81.46 & 78.21 & 72.98 & \bestscore{70.84} & 74.00 \\
    Vision-OPD & 9B & 83.60 & \bestscore{62.56} & \secondscore{87.75} & 84.83 & 71.47 & 68.22 & 76.40 \\
    VAD        & 9B & \secondscore{88.13} & \secondscore{61.62} & 87.17 & \secondscore{85.25} & \bestscore{76.00} & \secondscore{70.07} & \secondscore{78.04} \\
    \oursrow   & 9B & \bestscore{91.10} & 59.57 & \bestscore{89.75} & \bestscore{86.33} & \secondscore{75.86} & 69.95 & \bestscore{78.76} \\
    \bottomrule
  \end{tabularx}
\end{table*}

%% file: table/held_out_generalization.tex
\begin{table}[t]
  \centering
  \caption{Broader visual performance (\%, higher is better). $\operatorname{Avg}_3$ averages MMVP, MMStar, and POPE; $\Delta$ is relative to the scale-matched Base. Within each scale, the best and second-best results are \textbf{bold} and \underline{underlined}.}
  \label{tab:holdout-results}
  \small
  \setlength{\tabcolsep}{2pt}  
  \renewcommand{\arraystretch}{1.0}
  \begin{tabularx}{\columnwidth}{@{}l*{5}{R}@{}}
    \toprule
    Model & MMVP & MMStar & POPE & $\operatorname{Avg}_3$ & $\Delta$ \\
    \midrule
    \grouprow{tablegroup}{6}{Qwen3.5-4B}
    Base       & 60.00 & \bestscore{80.27} & 88.22 & \secondscore{76.16} & -- \\
    V-Zero     & 60.67 & 76.87 & 88.40 & 75.31 & $-$0.85 \\
    Vision-OPD & 58.67 & 78.07 & \secondscore{88.80} & 75.18 & $-$0.98 \\
    VAD        & \secondscore{62.00} & 77.53 & 88.72 & 76.08 & \secondscore{$-$0.08} \\
    \oursrow   & \bestscore{63.33} & \secondscore{78.90} & \bestscore{90.10} & \bestscore{77.44} & \bestscore{+1.28} \\
    \midrule
    \grouprow{tablegroup}{6}{Qwen3.5-9B}
    Base       & 68.67 & \bestscore{83.80} & 88.68 & 80.38 & -- \\
    V-Zero     & 66.67 & 79.40 & 87.86 & 77.98 & $-$2.41 \\
    Vision-OPD & 66.67 & 81.20 & 89.10 & 78.99 & $-$1.39 \\
    VAD        & \secondscore{70.00} & \secondscore{82.13} & \secondscore{89.46} & \secondscore{80.53} & \secondscore{+0.15} \\
    \oursrow   & \bestscore{71.33} & 82.10 & \bestscore{90.33} & \bestscore{81.25} & \bestscore{+0.87} \\
    \bottomrule
  \end{tabularx}
\end{table}

%% file: sec/4_related.tex
\section{Related Work}

\paragraph{On-policy distillation.}
Knowledge distillation transfers a teacher's predictive distribution to a
smaller or otherwise constrained student~\citep{hinton2015distillingknowledgeneuralnetwork,
kim-rush-2016-sequence}. For autoregressive models, a central difficulty is
exposure mismatch between teacher-generated sequences and the states visited
by the student. On-policy approaches supervise trajectories sampled
from the current student policy
\citep{agarwal2024onpolicydistillationlanguagemodels,gu2024minillm,
ko2024distillm,ko2025distillm2}. This principle has also been used to
internalize information supplied through a privileged context
\citep{ye2026onpolicycontext}. These methods establish student-generated
trajectories as an effective basis for dense token-level supervision. Our
work adopts the same on-policy setting and studies how the visual view that is used by
the teacher determines the meaning of that supervision.

\paragraph{Privileged visual supervision.}
\looseness=-1 Several multimodal OPD methods give the teacher visual information that is
easier to use than the student's full image. Vision-OPD transfers the advantage
of an evidence-centered crop to a full-image policy
\citep{yuan2026visionopdlearningfinedetails}. VAD uses predictions from clear
and evidence-degraded crops to attribute visual guidance and reconstruct a
student-anchored target~\citep{zhang2026vadattributingvisualevidence}.
ViCuR treats query-relevant visual cues as recoverable privilege
\citep{tian2026vicurvisualcuesrecoverable}. Other concurrent work gates
distillation with contrastive evidence views or routes privileged supervision
according to token-level advantages
\citep{sun2026vzeroanswerlabelfreeonpolicydistillation,
yu2026dopddualonpolicydistillation}. Together, these studies show that both the
source and allocation of privileged supervision matter. 

\paragraph{Counterfactual visual signals.}
\looseness=-1 Contrasting predictions under altered images has been widely used to expose
visual dependence. Visual contrastive decoding and its variants suppress
tokens that remain likely under corrupted or less informative visual views
\citep{leng2024visualcontrastivedecoding,chen2024halc,
lee2024delvevisualcontrastivedecoding}. Differential visual policies similarly
compare original, masked, and perturbed inputs to encourage sensitivity to
task-relevant evidence while retaining robustness to irrelevant changes
\citep{gao2026thinkingdeltas}. In multimodal OPD, counterfactual signals have
also been used for evidence gating
\citep{sun2026vzeroanswerlabelfreeonpolicydistillation}. These approaches
motivate using prediction differences as supervision, but the meaning of that
difference still follows from what the intervention changes. Our method makes
intervention design the central object of study.
Unlike decoding-time SDCD~\citep{ICLRsdcd}, \method{} learns structural
sensitivity in training with no inference overhead; unlike CVPD~\citep{cvpd},
it keeps local appearance instead of removing regions; and unlike
sequence-level VC-STaR~\citep{vcstar}, it gives dense token-level supervision.

%% file: sec/5_conclusion.tex
\section{Conclusion}

We introduced PSCD, a visual OPD method that uses intact and patch-shuffled evidence crops to construct token-level supervision. Patch shuffling preserves patch-local visual content while disrupting spatial relations and object--attribute bindings, allowing the teacher's prediction change to reveal corrections that depend on visual organization. At both scales, PSCD achieves the highest spatial and compositional averages among the evaluated Qwen3.5 methods, improves the scale-matched base model on all six fine-grained benchmarks, and gives the highest three-task average on MMVP, MMStar, and POPE. Overall, these results suggest that explicitly perturbing visual organization provides useful supervision beyond what simply degrading or removing the visual evidence can offer.

%% file: sec/X_suppl.tex
\clearpage
\setcounter{page}{1}

\makeatletter
\setlength{\@fptop}{0pt}\setlength{\@fpsep}{12pt plus 2fil}\setlength{\@fpbot}{0pt plus 1fil}
\def\cvprsect#1{\cvprsection[#1]{\texorpdfstring{\hskip -1em.~}{}#1}}
\def\cvprsubsect#1{\cvprsubsection[#1]{\texorpdfstring{\hskip -1em.~}{}#1}}
\makeatother
\titlecontents{section}[3.5em]
  {\vspace{0.5em}\bfseries}
  {\contentslabel{2.3em}}
  {\hspace*{-2.3em}}
  {\titlerule*[0.6pc]{.}\contentspage}
\titlecontents{subsection}[5.8em]
  {\vspace{0.2em}}
  {\contentslabel{2.3em}}
  {\hspace*{-2.3em}}
  {\titlerule*[0.6pc]{.}\contentspage}

\twocolumn[{%
  \vbox to 0.92\textheight{%
  \vfill
  \centering
  \Large\textbf{\thetitle}\\
  \vspace{0.5em}Supplementary Material\\
  \vspace{1.4em}
  {\large\bfseries Table of Contents for Appendix\par}
  \vspace{0.4em}
  \normalsize
  \begin{minipage}{0.86\textwidth}
    {\hypersetup{hidelinks}%
     \startcontents[appendix]%
     \printcontents[appendix]{}{1}{\setcounter{tocdepth}{2}}}
  \end{minipage}
  \vfill}%
}]
\appendix
\begin{table*}[t]
  \centering
  \small
  \setlength{\tabcolsep}{6pt}
  \renewcommand{\arraystretch}{1.12}
  \caption{Teacher response at the relation words of student answers.
  Divergences are averaged over relation words (nats). The low-sensitivity rate
  is the share of relation words for which all three divergences fall below 0.01 nats. The last row repeats
  the patch-shuffle measurement with the model after \method{} training as
  both student and teacher.}
  \label{tab:counterfactual-response}
  \begin{tabular}{@{}lcccc@{}}
    \toprule
    Intervention & JSD $\uparrow$ & Forward KL $\uparrow$ & Reverse KL $\uparrow$
      & Low-sensitivity rate (\%) $\downarrow$ \\
    \midrule
    Downsampling & 0.0824 & 0.4125 & 0.6704 & 29.2 \\
    Masking & 0.0513 & 0.2444 & 0.4378 & 34.6 \\
    Patch shuffle & 0.1238 & 0.6696 & 1.1981 & 17.3 \\
    \midrule
    Patch shuffle (after \method{} training) & 0.1365 & 0.6939 & 1.3362 & 11.2 \\
    \bottomrule
  \end{tabular}
\end{table*}
\null\newpage\null\newpage

\section{Counterfactual Response Diagnostic}
\label{app:counterfactual-response}

\paragraph{Examples.} The diagnostic in Figure~\ref{fig:pscd-motivation} and
Table~\ref{tab:counterfactual-response} uses 260 public examples randomly sampled
from the zero-shot test split of VSR (100, true captions only), the balanced
test-dev split of GQA (100), and the relative-position questions of
V$^\star$ Bench (60).

\paragraph{Annotation procedure.} The student first answers the question of
each example, and we take the relation words from the student's answer. GQA and
V$^\star$ Bench provide the questions, and we give the V$^\star$ Bench questions
without their answer options. VSR provides captions instead of questions, so we
form each question from the subject and object of the caption (``Where is the
car relative to the cat?'' for the caption ``The car is over the cat.''). The
relation words are all words of the student's answer that belong to spatial words, for example: \emph{above}, \emph{below}, \emph{behind},
\emph{front}, \emph{back}, \emph{left}, \emph{right}, \emph{top}, \emph{under},
\emph{beneath}, \emph{over}, \emph{inside}, \emph{outside}, \emph{between},
\emph{beside}, \emph{near}, \emph{next} (in \emph{next to}), \emph{edge},
\emph{middle}, \emph{opposite}, \emph{adjacent}, \emph{parallel}, and
\emph{perpendicular}. The
teacher reads the student's answer, and we measure its next-token distribution
at the first token of each relation word.

\paragraph{Teacher and views.} The student and the teacher are both the
Qwen3.5-4B that training starts from, with thinking disabled. The student
samples one answer per example, and the teacher reads
exactly the sampled tokens. Each image is resized to at most
$512\times512$ pixels with both sides divisible by 32. Downsampling shrinks
each side to 10\% with bilinear interpolation and restores the size with
nearest-neighbor interpolation. Masking fills a centered rectangle covering
50\% of the image with gray. Patch shuffling applies a uniformly random
permutation to a $16\times16$ grid of blocks.

\paragraph{Measures.} Let $p_i$ and $p_i^{(m)}$ denote the teacher's
full-vocabulary next-token distributions at relation word $i$ of a
student answer, under the intact image and intervention $m$. We measure the response with
three divergences, using natural logarithms:
\begin{equation}
    \operatorname{JSD}\bigl(p_i,p_i^{(m)}\bigr),\qquad
    \operatorname{KL}\bigl(p_i\,\|\,p_i^{(m)}\bigr),\qquad
    \operatorname{KL}\bigl(p_i^{(m)}\,\|\,p_i\bigr).
\end{equation}
Table~\ref{tab:counterfactual-response} averages each divergence over all the relation words and reports the low-sensitivity rate at a threshold of
$0.01$ nats, the percentage of relation words for which all three divergences fall below 0.01 nats.

\section{Evaluation Protocol Details}
\label{app:evaluation-protocol}

\paragraph{Inference.} Every model receives the original image and the
benchmark question. The evidence crop and the patch permutation are used only
during training, and evaluation takes a single model response without
test-time crop selection or search. For the Qwen3.5-based results, we disable thinking, allow at
most 8,192 new tokens, and sample with temperature 0.7, top-$p$ 0.8, and
top-$k$ 20. Each model is evaluated with three evaluation seeds on the same trained checkpoint, and we report the mean over seeds. 

\paragraph{Spatial and compositional benchmarks.} \Cref{tab:benchmark-series}
uses SAT, OmniSpatial, VSR, DA-2K, CV-Bench 2D, and CV-Bench 3D, each scored by
question-level accuracy. Answers are extracted with a fixed rule-based parser. A
compositional item counts as correct only when all of its queries are
answered correctly: the two text and two image queries of a Winoground example
(the group score), the three caption queries of a SugarCrepe++
item, and the four circular option orders of a CRPE question. CV is the
unweighted mean of CV-Bench 2D and 3D, the spatial $\operatorname{Avg}_6$
weights the six spatial benchmarks equally, and $\operatorname{Avg}_3$ averages
the three compositional benchmarks.

\paragraph{Fine-grained benchmarks.} For the six benchmarks in
\cref{tab:main-results}, we use the prompts and answer scoring of the official
Vision-OPD evaluation pipeline. Answer extraction and rule-based matching are
applied first, and GPT-OSS-120B judges the remaining responses against the
reference answer. We report the percentage of correct questions for each
benchmark and the unweighted mean of the six scores, treating the English and
Chinese MME-RealWorld sets separately.

\paragraph{Broader benchmarks.} In \cref{tab:holdout-results}, MMVP is scored
over 150 question pairs, and a pair is correct only if both answers are
correct. MMStar uses question-level accuracy, and POPE reports the mean F1
over its adversarial, popular, and random splits. $\operatorname{Avg}_3$ is
the unweighted mean of the three scores.

\paragraph{External models.} In \cref{tab:benchmark-series}, we evaluate
GPT-5.2, GPT-5.4, Gemini 3 Flash, Gemini 3.1 Pro, Kimi-K2.6, and GLM-4.6V
ourselves. These models differ from the Qwen3.5 backbone in
architecture, training data, and compute, so they serve as reference points.

\section{Efficiency}
\label{app:efficiency}

\subsection{Inference Efficiency}
\label{app:inference-efficiency}

\begin{figure}[h]
  \centering
  \includegraphics[width=\columnwidth]{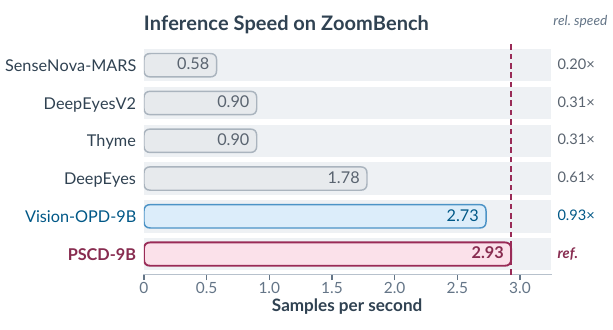}
  \caption{Inference speed on ZoomBench in samples per second; the right
    column gives each speed relative to \method{}-9B. \method{}-9B keeps
    single-pass inference. }
  \label{fig:inference-speed}
\end{figure}

\looseness=-1 \method{} changes only the training objective. The trained student keeps the
architecture and parameter count of its Qwen3.5 initialization and answers
from the full image alone, so inference uses no teacher, no evidence crop,
and no patch shuffling. Its cost per generated token therefore equals that of
the base model. We compare the inference speed of \method{}-9B with
Vision-OPD-9B and with the thinking-with-images methods
DeepEyes, Thyme, DeepEyesV2, and SenseNova-MARS, measured as the inverse of
the average per-sample inference time on ZoomBench. As shown in
\cref{fig:inference-speed}, \method{}-9B reaches 2.93 samples/s, comparable
to Vision-OPD-9B at 2.73 samples/s and faster than the agentic baselines.
Unlike agentic and tool-use methods, \method{} needs no iterative crop or
search operations at inference.




\begin{figure}[!t]
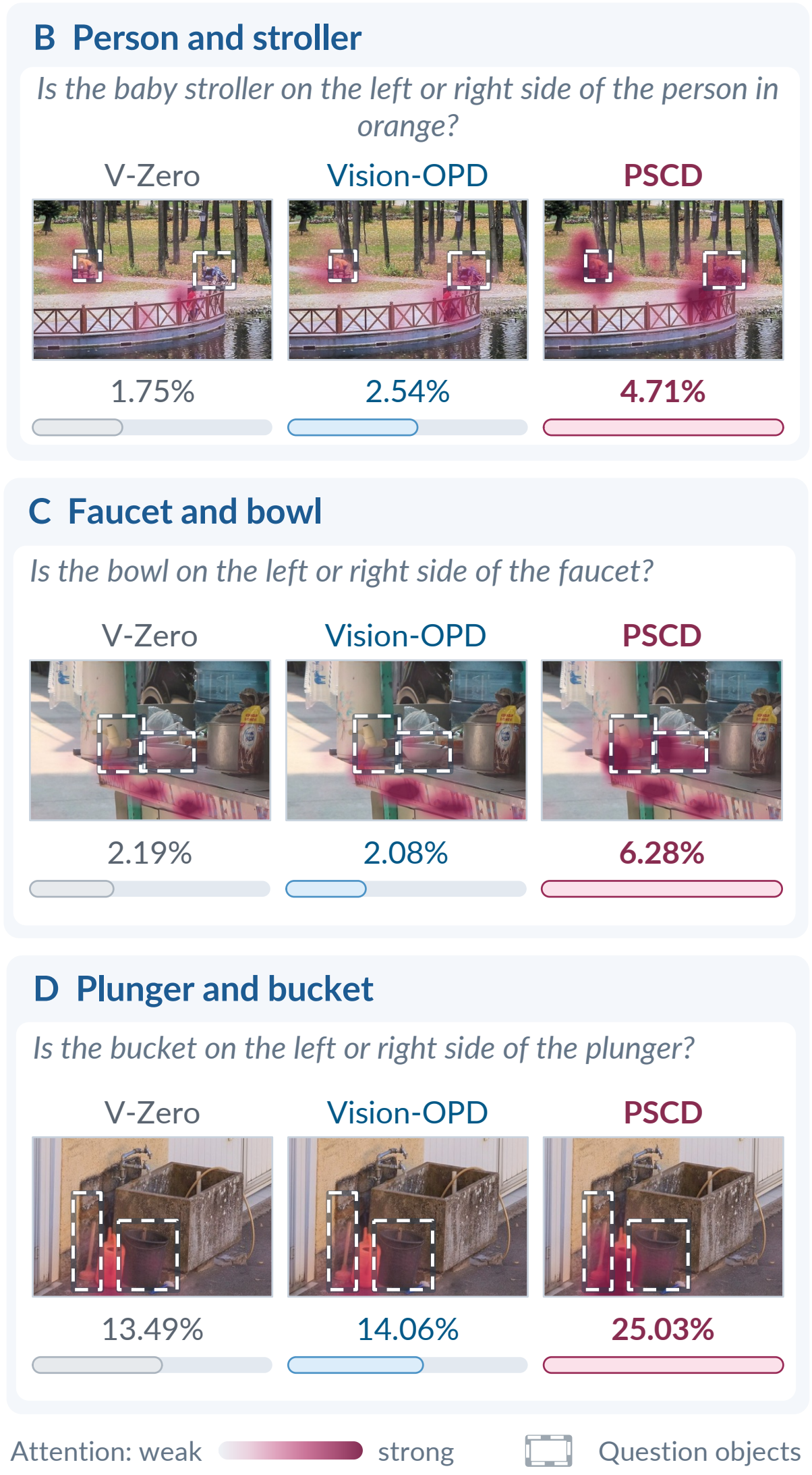

  \centering
  \includegraphics[width=0.95\columnwidth,trim=227.0 153.6 0 0,clip]{figures/attention_relation_grid.pdf}\\[3pt]
  \includegraphics[width=0.95\columnwidth,trim=0 20.3 227.7 132.8,clip]{figures/attention_relation_grid.pdf}\\[3pt]
  \includegraphics[width=0.95\columnwidth,trim=227.0 20.3 0 132.8,clip]{figures/attention_relation_grid.pdf}\\[2pt]
  \includegraphics[width=0.95\columnwidth,trim=104.5 3 122.3 263.5,clip]{figures/attention_relation_grid.pdf}
  \caption{Three more V⋆ spatial-relation questions (B–D); question A is shown in Fig. 8. Each panel shows the same image crop
    under V-Zero, Vision-OPD, and \method{}; every model received the full
    image. White dashed boxes mark the two question objects. Percentages give
    the normalized attention on visual tokens that overlap either box. Color
    scales are shared across methods within each panel and clipped at
    $H(p)=0.005$ for B and C and $H(p)=0.04$ for D.}
  \label{fig:attention-grid}
\end{figure}

\section{Object Integrity under Patch Shuffling}
\label{app:object-integrity}

\looseness=-1 Our counterfactual analysis relies on patch shuffling to disrupt global spatial arrangements while preserving local visual cues for object recognition. If a transformation destroys object-level evidence, changes in the teacher's relation predictions could simply stem from failing to recognize the objects rather than from altered spatial structure. To verify that local object recognizability remains largely intact, we evaluate both geometric overlap and teacher recognition at the patch level.

\paragraph{Geometry.}
We use SAM to obtain a segmentation mask for each target object within the evidence region. When shuffling the image into a grid, we apply the exact same permutation to the object masks. For each object, we compute the IoU between its shuffled mask and every individual patch, keeping the highest value. Averaging these per-object maxima yields \textbf{Max IoU}, which quantifies how much of an object remains concentrated within a single patch after shuffling. A higher Max IoU indicates that the best-matching patch captures a larger, cleaner portion of the object with less background clutter.

\paragraph{Recognition.}
Beyond geometric overlap, we test whether the local visual evidence inside a single transformed patch is sufficient for the teacher VLM to actually identify the object. After applying patch shuffling, downsampling, or masking to the evidence region, we use the object mask to select a patch containing part of the target object. We feed this isolated patch back into the teacher VLM and query object presence (e.g., ``Is there a dog in this patch?''). We report the accuracy of these queries as \textbf{Recognized}.

\begin{table}[!ht]
  \centering
  \footnotesize
  \setlength{\tabcolsep}{4pt}
  \caption{Object integrity and patch-level recognition across evidence-region transformations. \textbf{Max IoU} is the mean best-patch IoU (\%) across target objects. \textbf{Recognized} is the accuracy (\%) of the teacher's object-presence judgments on isolated patches containing part of the target object. Values after $\pm$ denote half-widths of 95\% bootstrap intervals over 10{,}000 resamples.}
  \label{tab:object-integrity}
  \begin{tabular}{@{}lcc@{}}
    \toprule
    View & Max IoU & Recognized \\
    \midrule
    Intact & -- & 100 \\
    Shuffle $8\times8$ & 37.4\pmci{0.9} & 58.3\pmci{5.1} \\
    Shuffle $16\times16$ & 47.7\pmci{0.8} & 89.0\pmci{4.0} \\
    Shuffle $32\times32$ & 34.2\pmci{0.9} & 76.5\pmci{3.8} \\
    Downsampling $\times0.1$ & -- & 13.1\pmci{3.3} \\
    Masking 50\% & -- & 31.3\pmci{5.1} \\
    \bottomrule
  \end{tabular}
\end{table}

\paragraph{Findings.}
Among all shuffle granularities, the $16\times16$ grid best preserves local object integrity, achieving the highest Max IoU (47.7\%) and patch-level recognition accuracy (89.0\%). In contrast, alternative corruptions  severely degrade object recognizability: recognition drops to 31.3\% under 50\% masking and 13.1\% under $\times0.1$ downsampling. Combined with the shifts in the teacher's predictions on relation tokens (\cref{fig:pscd-motivation}), these results confirm that $16\times16$ patch shuffling isolates spatial structure as the primary factor driving prediction changes with minimal loss to local object evidence.

\section{Analysis Setting Details}
\label{app:analysis-settings}

\subsection{S-Space Probing}
\label{app:sspace}

\looseness=-1 S-Space~\cite{shi2026sspace}, the probe used in \cref{sec:sspace-analysis}, assumes
that the position of an object relative to the viewer is linearly encoded in
the hidden state of its object-name token. It identifies a three-dimensional
linear subspace of one middle layer of a multimodal language model, with one
axis each for the horizontal (left/right), vertical (above/below), and depth
(close/far) directions in the input image.

\paragraph{Identifying the axes.} The axes are derived from the model's own
answer logits on relative spatial questions about two objects, such as ``Is
the apple to the left or right of the cup?''. For axis
$g\in\{x,y,z\}$ (horizontal, vertical, depth) and prompt $j$, let $s_{j,g}$ be
the logit of the first answer word minus that of the second (right minus left,
above minus below, close minus far), and let $h_{\mathrm{qry}}$ and
$h_{\mathrm{ref}}$ be the hidden states at the last tokens of the query and
reference object names. S-Space takes the role-antisymmetric gradient
\begin{equation}
  a_{j,g}=\tfrac{1}{2}\bigl(\nabla_{h_{\mathrm{qry}}}s_{j,g}
          -\nabla_{h_{\mathrm{ref}}}s_{j,g}\bigr)
\end{equation}
and sets the axis $w_g$ to the normalized mean of $a_{j,g}$ over prompts,
which cover several question templates per axis and both orders of the two
objects.

\paragraph{Reading out.} With $W=[w_x,w_y,w_z]$, the readout of the object at
token $k$ is its coordinate vector $u_k=W^{\top}h_k$, which requires only a
forward pass. \cref{fig:sspace-analysis}(b) shows the readout of the query object; on
the horizontal axis, a negative value places it toward the left and a positive
value toward the right. For a question about a query and a reference object,
the answer along axis $g$ follows the sign of the margin
\begin{equation}
  d_g=u_{\mathrm{qry},g}-u_{\mathrm{ref},g}
     =w_g^{\top}\bigl(h_{\mathrm{qry}}-h_{\mathrm{ref}}\bigr);
\end{equation}
for example, a positive horizontal margin places the query to the right of the
reference. The readout layer is the middle layer whose margins give the
highest validation accuracy averaged over the three axes.

\subsection{Attention Visualization}
\label{app:attention}

We compare the 4B models of V-Zero, Vision-OPD, and \method{} on four
V$^\star$ questions, each asking for the left--right relation between two
objects. Every model receives the full image, and the answers come from greedy
decoding on the same prompt. Separately, we append a shared ``Final answer:''
cue and probe the attention of its final token $q$. For each head, we
normalize the attention over the visual tokens $\mathcal V$ and then average
over the $N_h$ heads and the last four full-attention layers
$\mathcal L=\{19,23,27,31\}$ of Qwen3.5-4B:
\begin{equation}
    H(p)=\frac{1}{|\mathcal L|N_h}
    \sum_{\ell\in\mathcal L}\sum_{h=1}^{N_h}
    \frac{A^{(\ell,h)}_{q,p}}{\sum_{p'\in\mathcal{V}}A^{(\ell,h)}_{q,p'}}.
\end{equation}
The object boxes are identical across methods, and the three methods share
one heatmap scale for each question. The percentage in each panel is the
share of $H$ on visual tokens that overlap either object box.

Question A is the example in \cref{fig:patch-shuffle-attention}, and
\cref{fig:attention-grid} shows questions B--D. A and B involve separated
objects, and C and D involve small adjacent objects. In A, V-Zero and Vision-OPD attend
mainly to the telephone booth and answer \emph{left}, while \method{} also
attends to the pillar box and correctly answers \emph{right}. In C, \method{}
highlights both the faucet and the bowl and correctly answers \emph{right},
while both baselines answer \emph{left}. The stroller in B and the
bucket--plunger pair in D show the same increase in attention to both
question objects. Across A--D, visual tokens that overlap either object box
receive 8.65\%, 4.71\%, 6.28\%, and 25.03\% of \method{}'s visual attention,
compared with 3.17\%, 2.54\%, 2.19\%, and 14.06\% for the stronger baseline
in each case.

\section{Qualitative Examples Across Benchmarks}
\label{app:appendix-qualitative-examples}

\begin{figure}[h]
  \centering
  \includegraphics[width=0.75\columnwidth,trim=9 7 324 42,clip]{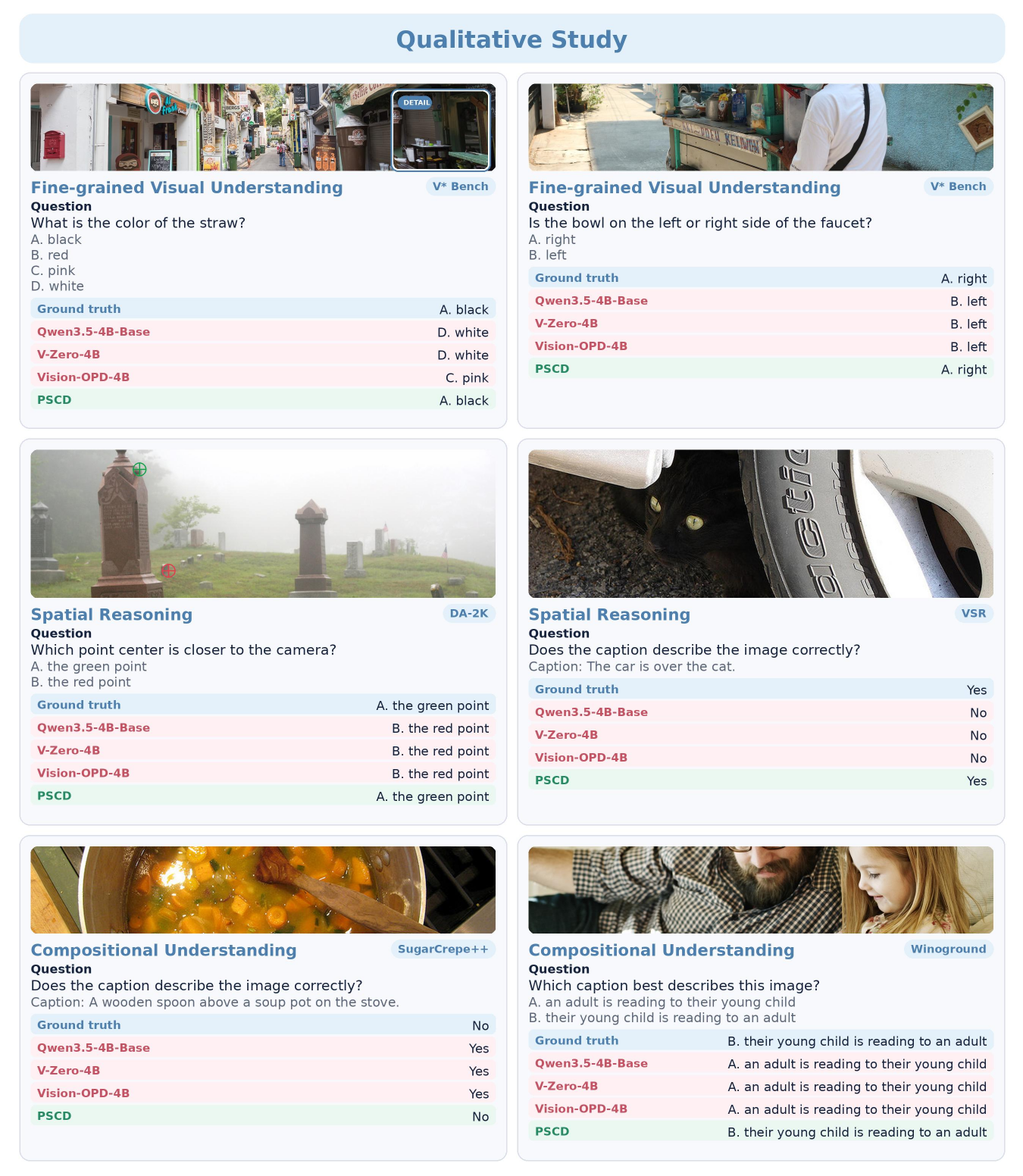}
  \caption{\textbf{Held-out examples (1/2)} from the matched 4B evaluation:
    fine-grained visual understanding (V$^\star$ Bench), spatial reasoning
    (DA-2K), and compositional understanding (SugarCrepe++). We selected items
    that \method{} answers correctly while Qwen3.5-4B-Base, V-Zero-4B, and
    Vision-OPD-4B do not; all answers come from the saved evaluation
    responses. Each panel lists the ground truth and every model's answer,
    with green rows correct and red rows incorrect. The inset in the first
    panel enlarges the relevant region for display; all models received the
    full image.}
  \label{fig:qualitative-study}
\end{figure}

\Cref{fig:qualitative-study,fig:qualitative-study-2} show six held-out
questions that \method{} answers correctly and other 4B baselines miss.

\begin{figure}[h]
  \centering
  \includegraphics[width=\columnwidth,trim=324 7 9 42,clip]{figures/qualitative_study.pdf}
  \caption{\textbf{Held-out examples (2/2)}: fine-grained visual understanding
    (V$^\star$ Bench), spatial reasoning (VSR), and compositional
    understanding (Winoground). Selection and format follow
    \cref{fig:qualitative-study}.}
  \label{fig:qualitative-study-2}
\end{figure}